\documentclass[conference]{IEEEtran}
\def\IEEEtitletopspace{18pt}
\IEEEoverridecommandlockouts

\usepackage{cite}
\usepackage{amsmath,amssymb,amsfonts}
\usepackage[noend]{algpseudocode}
\usepackage{graphicx}
\usepackage{textcomp}
\usepackage{xcolor}
\usepackage{algorithm}
\usepackage{eso-pic}
\AddToShipoutPictureBG*{%
  \AtPageUpperLeft{%
    \put(\LenToUnit{0.5\paperwidth},\LenToUnit{-1.0cm}){%
      \makebox[0pt][c]{\parbox{0.85\paperwidth}{\centering\scriptsize
        \textcopyright~2024 IEEE. Personal use of this material is permitted.
        Permission from IEEE must be obtained for all other uses, in any current
        or future media, including reprinting/republishing this material for
        advertising or promotional purposes, creating new collective works, for
        resale or redistribution to servers or lists, or reuse of any copyrighted
        component of this work in other works.\\[2pt]
        Accepted version of the paper published in 2024 IEEE Intelligent Vehicles
        Symposium (IV), DOI: 10.1109/IV55156.2024.10588409}}}%
  }}
  
\def\BibTeX{{\rm B\kern-.05em{\sc i\kern-.025em b}\kern-.08em
    T\kern-.1667em\lower.7ex\hbox{E}\kern-.125emX}}
\begin{document}

\title{LOGIC: LiDAR-Only Geometric-Intensity Channel-based Drivable Area Estimation in Urban Environments
\thanks{This work has been funded by MCIN/AEI/10.13039/501100011033 and by ERDF A way of making Europe with the project DISCERN (PID2021-125850OB-I00).}
}

\author{\IEEEauthorblockN{Juan Luis Hortelano, Victor Jimenez-Bermejo and Jorge Villagra}
\IEEEauthorblockA{\textit{Centre for Automation and Robotics} \\
\textit{CSIC - Universidad Politécnica de Madrid}\\
Email: [juanluis.hortelano, victor.jimenez, jorge.villagra]@csic.es}}

\maketitle

\begin{abstract}
Autonomous vehicles today are highly dependent on high-definition maps of the area they navigate in. This creates economic barriers in the way of the massive deployment of this technology, which can be overcome by estimating the drivable area onboard the autonomous vehicle. This task has been exhaustively explored using RGB cameras while LiDAR-only approaches are less common. In this paper, we propose LOGIC: a LiDAR-Only Geometric-Intensity Channel-based method for drivable area estimation. Our approach first obtains proposals of the drivable area by leveraging different pointcloud analysis procedures, including geometrical features, intensity evaluation and relations between neighbouring points. Then, these proposals are modeled as probabilistic drivability estimations and fused over time on a grid. This way of proceeding allows for a comprehensive analysis of the LiDAR data while also producing robust estimations. In addition, grid-level fusion enables the potential accommodation of additional navigable area detection methods or sensor inputs. Our method is able to match the performance of state-of-the-art methods without training or case-by-case parameter tuning while being tested on over 37000 LiDAR frames in the Waymo Open Dataset\cite{waymodataset}.
\end{abstract}


\section{Introduction}
Detecting drivable area is one of the key enablers of real autonomy for autonomous driving systems. To obtain this information, autonomous vehicles usually rely on high-definition maps~\cite{medina2023ia,trentin2023multi,jimenez2023object}. However, these tend to be costly while complicating the integration of possible updates in the drivable area layout. In order to overcome these drawbacks, it is important that autonomous vehicles acquire the capability of making accurate online estimations about the areas designed to be traversed, i.e. sidewalk vs road.

In recent years, there has been a development push to produce accurate drivable area estimations that has been helped by the publication of large-scale perception datasets such as~\cite{kitti, waymodataset, nuscenes, wilson2023argoverse}. All of these offer different benchmarks where it is common to see RGB algorithms dominating the scene. This has been caused by the influx of learning-based techniques from the field of computer vision that apply algorithms developed to segment images to autonomous system applications. Some examples of these algorithms are SNE-RoadSeg~\cite{fan2020sne}, YOLOP~\cite{wu2022yolop} or HybridNets~\cite{vu2022hybridnets}.

However, despite the dominance of image-based approaches, autonomous vehicles usually employ a variety of sensors that leverage their plurality in situations when one of them falls short. Adverse situations require algorithms specifically tailored for each sensor in order to produce fallback estimations that avoid complete failure on top of a framework that is able to fuse them to create a coherent drivable area estimation. 

In this paper, the research is focused on producing drivable area estimations using 3D LiDAR only. Drivable area estimation using LiDAR is a less mature field than RGB that still has no clear leader~\cite{hortelano2023recent}. LiDAR-only methods can be divided into two major taxonomical families: learning-based and non-learning-based. 

Learning-based LiDAR-only methods are trained on labelled pointclouds to produce point-by-point segmentation. A common learning-based technique is to project the pointcloud onto a range image and then use a convolutional neural network to find features on the image and segment it. Rangenet++~\cite{rangenet++} follows this procedure using a encoder–decoder hourglass-shaped architecture. Another approach is to learn directly on the raw unordered pointcloud. PointNet~\cite{qi2017pointnet} uses max-pooling to combine features and generate permutation-invariant feature extractors. Learning-based methods have shown excellent performance in recent years, but they have a strong dependency on the availability of abundant labeled training data. Some approaches to reducing this dependency can be found in \cite{liu2022less, min2023occupancy}.

\begin{figure*}[htbp]
\centerline{\includegraphics[width=\textwidth]{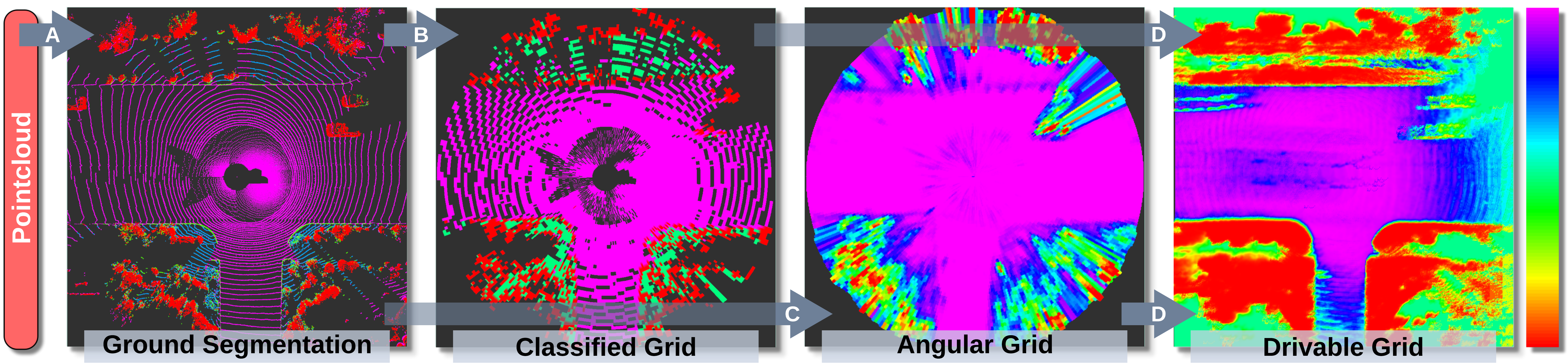}}
\caption{Block diagram of the drivable area estimation approach. Each arrow corresponds to an algorithm stage. The color coding represents drivability with colder to warmer colors meaning more drivable to less drivable.}
\label{fig:algorithm}
\end{figure*}

Non-learning-based LiDAR-only algorithms try to fit mathematical models or probabilistic frameworks to previously detected geometrical features on the pointcloud. For example, the work presented in~\cite{curbdetection} uses RANSAC to extract the ground plane. Then, it performs sliding-beam segmentation to divide the extracted ground into regions of interest and use them to find road curbs through angle thresholding. It shows promising results, but only in a few selected cases. The authors in~\cite{doubleprojection} use a min-maxing process to generate an elevation grid and a LiDAR projection process to generate a range image. Then they do forward flood fill in the elevation grid to detect reachable area and apply a smoothness constraint in the range image to find road proposals. Finally, they fuse both using Bayesian decision theory. This method works well on positive obstacles, but falls short when dealing with negative obstacles. The method proposed in~\cite{certad2022road} uses the intensity information that modern LiDARs offer to detect road markings by applying an adaptive thresholding based on Otsu’s method~\cite{otsu}. Although this method shows notable precision in driving lane detection, its performance falls below expectations in addressing unmarked drivable areas, such as driveways or intersections. Another interesting method is the Bayesian Generalized Kernel (BGK)~\cite{shan2018bayesian}, which is how a dense height grid from sparse height data is created; then, drivable area estimations are generated by thresholding angle differences. Lastly, the authors in~\cite{byun2015toward} proposed a promising method for Bayesian fusion of different drivable area proposals derived from a pointcloud. Though this approach is only tested on a small dataset of 100 frames. 

In this context, we propose LOGIC, an algorithm that seamlessly incorporates two groundbreaking components into a unified system. Its main building blocks are:
\begin{itemize}
    \item a LiDAR-only drivable area estimation approach that uses geometrical features plus beam intensity.
    
    \item a probabilistic framework that can fuse several noisy inputs together to produce a robust drivable area estimation 
\end{itemize}

The proposed algorithm has been extensively tested in challenging urban environments with a variety of intersections, medians, driveways and active traffic, and is able to outperform other state-of-the-art methods without case-by-case parameter tuning.

\section{LiDAR-Only Geometric-Intensity Channel-Based Drivable Area Estimation}
The purpose of our approach is to produce drivable area estimations using only LiDAR scans as a data source. The approach combines three main components: the detection of geometrical features directly in the pointcloud, the reflected intensity of the LiDAR beams and the estimation of angle gradients in a height grid. It then fuses these sources of noisy information, treated as observations, in a grid together with previous frames, to produce a dense and robust representation of the drivable area.

This section describes the algorithm in three main steps: First, Subsection~\ref{sec:ground_segmentation} introduces how the raw pointcloud is processed to extract the ground and other relevant points of the drivable area. Second, Subsection~\ref{sec:classified_grid} shows how pointcloud classification is modeled on a polar grid to generate a classified grid. Third, Subsection~\ref{sec:angular_grid} presents the procedure of incorporating the segmented ground to infer missing height information caused by gaps in the LiDAR data. This process produces a dense height grid that, in turn, facilitates the creation of an angular difference grid. Finally, Subsection~\ref{sec:drivable_grid} describes the fusion process of the generated grids together with previous time frames to produce a probabilistic Drivable Grid. Figure~\ref{fig:algorithm} shows a breakdown of the approach in stages, each corresponding with a relevant subsection.

\subsection{Ground Segmentation}\label{sec:ground_segmentation}

\begin{figure}[htbp]
\centerline{\includegraphics[width=0.9\linewidth]{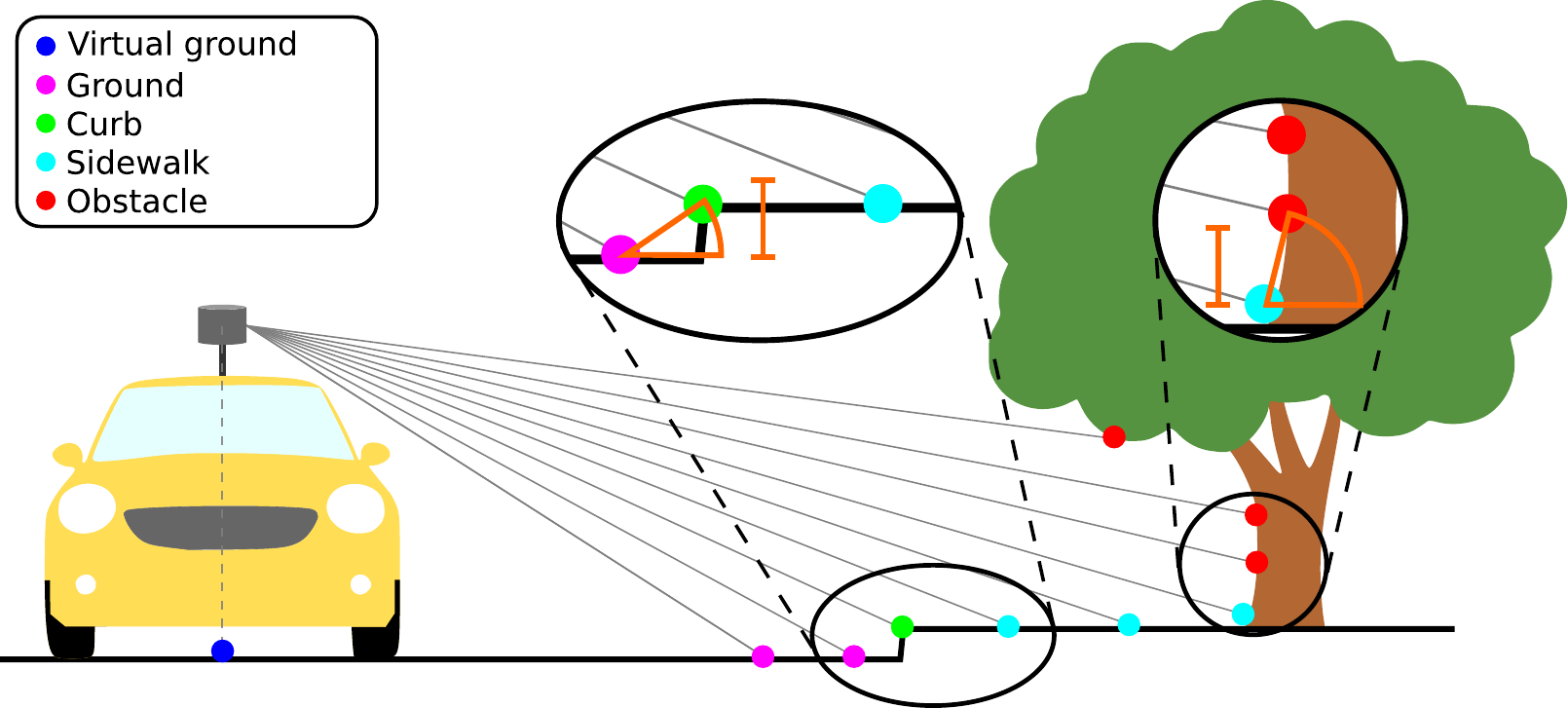}}
\caption{Channel-based ground segmentation algorithm.}
\label{fig:channel_based}
\end{figure}

The first step is to perform a coarse ground segmentation of the pointcloud data based on a modified version of the work published in \cite{channel_based} to also label curbs and sidewalks. The approach divides the pointcloud into clusters of points with the same azimuth angle and ordered by radial distance. Those clusters are referred to as channels. Then, under the assumption that the ground height does not change greatly between LiDAR scans, channels are analysed point by point from closest to the car to furthest while classifying them. Four different labels can be assigned to each point: \textit{ground, obstacle, curb} and \textit{sidewalk}. Figure~\ref{fig:channel_based} shows an example of the process. 

The labelling of each point relies on its relation with the previous point in the channel under the assumption that the pointcloud is ordered. This means that every point has data regarding its position relative to others in terms of angle and distance. This is considered to be a safe assumption since most modern LiDAR sensors provide this information. 
The algorithm starts by creating a virtual ground point directly below the sensor and using it as the first point. Then, several heuristic rules are applied as the algorithm travels through the channel checking for the point type depending on the previous point type.  

If the previous point is \textit{ground}, the algorithm applies two rules for tentative \textit{obstacle} fitting:
\begin{itemize}
    \item Maximum slope: If the angle between the current point and the previous point goes over a threshold it is classified as \textit{obstacle}.
    \item Abnormal distance: If the current point is closer to the sensor than the previous point measured in Euclidean distance then the point is marked as \textit{obstacle}.
\end{itemize}

After that, another rule is applied in order to confirm the point as \textit{obstacle} or mark it as \textit{curb}:
\begin{itemize}
    \item Relevant height difference: If the difference between a tentative \textit{obstacle} point and the last confirmed \textit{ground} point exceeds a threshold, the point is marked as \textit{obstacle}; otherwise, it is marked as \textit{curb}.
\end{itemize}

These rules can be observed at the points that appear in Figure~\ref{fig:channel_based}. First, in the red points on the tree where the rule of maximum slope is triggered and confirmed by the height difference criterion. Therefore classifying the points that hit the tree as \textit{obstacle}. On the other hand, the green point is not confirmed by height difference and is accordingly classified as \textit{ curb}.

The transitional nature of \textit{curb} points makes them useful to detect areas between two flat surfaces. Thus, the points that follow a \textit{curb} point in a channel are automatically marked as \textit{sidewalk} while being constantly checked for \textit{obstacle} fitting. Figure~\ref{fig:channel_based} shows an example of this occurrence in the green and subsequent cyan points.

Then, \textit{obstacle} points are checked for \textit{ground} condition, which is defined by meeting all of these three heuristics:
\begin{itemize}
    \item Expected distance: The studied point needs to be further away from the sensor than the previous point.
    \item Height reduction: The height of the point needs to be smaller than the previous point.
    \item Similar height to the last ground point: The height of the studied point needs to be within a threshold of the height of the last confirmed \textit{ground} point.
\end{itemize}

\noindent If all of these conditions are met, the point can be classified as \textit{ground}. This process is then repeated for every channel, producing a completely segmented pointcloud.

\subsection{Classified Grid}\label{sec:classified_grid}

Taking advantage of the pointcloud classification introduced in the previous section, an observed grid, named Classified Grid, is computed. To accomplish this, points labeled as \textit{ground}, \textit{curb} and \textit{sidewalk} are rasterized onto a polar grid, with each cell storing the corresponding label. If points with different labels fall under the same cell, the most conservative label in terms of drivability prevails, i.e. \textit{curb} over \textit{sidewalk} and \textit{ground}; and \textit{sidewalk} over \textit{ground}.

A polar grid was selected over a Cartesian grid because it better reflects the nature of the LiDAR sensor; the beams hit the space in a rotating manner that resembles circles, and they become more sparse as they hit further away from the sensor. Both of these features are adequately represented on a polar grid that divides its cells by azimuth and radial distance and increases in size as they travel away from the center of the grid. %Polar grids are also usually more efficient since they can use less cells to represent the same space. 

\subsection{Angular Grid}\label{sec:angular_grid}
The third stage of the algorithm consists in generating an observed grid of angular differences, called Angular Grid, that models drivability by checking for abrupt changes in the ground. This is computed by comparing the angle formed by the normal vector of adjacent cells. %The process to generate the necessary dense representation without the information gaps that occur naturally on a LiDAR frame is to propagate observed heights to form a dense estimated height grid.
The following subsections describe the sequential steps for generating the Angular Grid.
 
\subsubsection{Estimated Height Polar Grid}\label{sec:obs_height}

In order to generate the necessary height grid with dense information, the first step consists of projecting the height of the \textit{non-obstacle} points from the Channel-based ground segmentation stage onto a sparse observed height polar grid. 

First, the surrounding area is divided into polar grid cells defined in terms of angle and radial distance with corresponding resolutions $\Delta \theta$ and $\Delta r$. The observed height stored in each cell is computed by averaging the z coordinate of all the points that fall within the resolution range of a cell.

\begin{figure}[htbp]
\centerline{\includegraphics[width=0.6\linewidth]{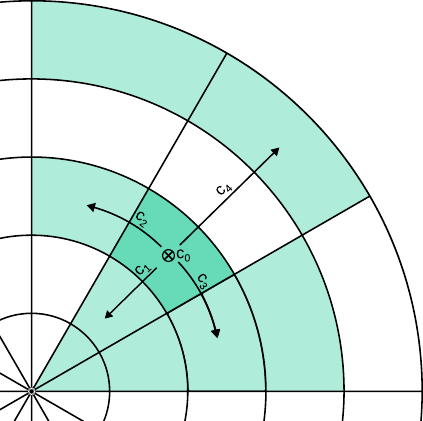}}
\caption{Height estimation in a polar grid. The cell in dark green tone represents the cell being studied and the cells in clear green tone represent cells with observed heights. The arrows point to the neighbouring cells influencing the studied cell. Cells with no observation are represented in white.}
\label{fig:polar_grid}
\end{figure}

Once the observed polar grid has been filled with the available height information, the next stage is to produce a dense polar grid that fills the gaps that occur naturally in LiDAR sensor data. The result of this process is an estimated height polar grid. The estimated height of each cell is computed using a weighted average sum of the heights of the neighboring cells. Five cells in total are studied; the previous and following cells both radially and angularly plus the one directly underneath. Because the sparsity grows radially, a term is introduced to propagate height between two known cells. The propagation is achieved by interpolating the height between the previous and following cells. The equations that define this computation are:

\begin{equation}
    E_{\theta,r} = \frac{F(C_4)+\sum_{0}^{3}w_iC_i}{\sum_{0}^{4}w_i}\label{eq:estimated1}
\end{equation}
\begin{equation}
    F(C_4)=\frac{O_{\theta,r+n\Delta r}-E_{\theta,r-\Delta r}}{n} + E_{\theta,r-\Delta r}\label{eq:estimated2}
\end{equation}

\noindent where $E_{\theta,r}$ is the computed estimated height for the cell at azimuth angle $\theta$ and radial distance $r$, $C_i$ represents the height of the neighboring cell $i$ and $w_i$ is the assigned weight to that cell. $F(C_4)$ is an interpolation function that is used to approximate the height of sloped areas when LiDAR information is sparse in the radial direction. In \eqref{eq:estimated2} $n$ is the number of cells with no observed height between the studied cell and the first cell with observed height in the radial direction. $O_{\theta,r+m\Delta r}$ is the observed height of the first cell found, in meters, in the radial direction and $E_{\theta,r-\Delta r}$ is the estimated height of the previous cell in the radial direction. Figure~\ref{fig:polar_grid} shows a diagram of this process at work. In it, is possible to see how the height of the studied cell is computed using the height of five adjacent observed cells, including the one underneath.

\subsubsection{Angular Polar Grid}\label{sec:angle_polar}
After generating a dense height polar grid, the next step is to compute a polar grid that contains angle differences to identify abrupt changes on the ground. First, inspired by the approach in \cite{bgk}, the normal vectors are computed for each cell in the polar grid of estimated height using:

\begin{equation}
    \overrightarrow{v_{\theta,r}} = \overrightarrow{(E_{\theta,r+\Delta r}-E_{\theta,r-\Delta r})} \times \overrightarrow{(E_{\theta + \Delta \theta,r}-E_{\theta - \Delta \theta,r})}\label{eq:angle}
\end{equation}
\noindent where $\overrightarrow{v_{\theta,r}}$ is the resulting normal vector for the studied cell that is computed by comparing the estimated heights of the adjacent cells  and doing a cross product of the result. $\overrightarrow{v_{i}}$ is the normal vector of the adjacent cells.
Then, having a normal computed for every cell in the polar grid, the angle difference is computed as follows:
\begin{equation}
   \alpha_{\theta,r} = \frac{\sum_{0}^{3}\arccos\left(\frac{\overrightarrow{v_{\theta,r}} \cdot \overrightarrow{v_{i}}}{\left| \overrightarrow{v_{\theta,r}} \right| \left| \overrightarrow{v_{i}} \right|}\right)}{4}   
\end{equation}
\noindent where $\alpha_{\theta,r}$ is the resulting angle difference computed as the sum of the angle differences in relation to its cell neighbourhood. Once the polar grid of angle differences has been created, the generation of the Angular Grid is completed.

\subsection{Drivable Grid}\label{sec:drivable_grid}

Lastly, the Classified Grid and the Angular Grid are transformed into Cartesian grids, then modeled as drivable probabilities, to finally be fused using an approach based on an occupancy grid that instead of addressing obstacles uses drivable area. Therefore, the Drivable Grid is a grid of probability where higher probabilities represent drivable areas and lower probabilities non-drivable areas.  

\subsubsection{Cartesian Grid Rasterization}
\begin{figure}[htbp]
\centerline{\includegraphics[width=0.6\linewidth]{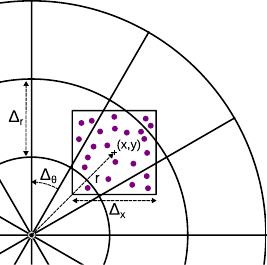}}
\caption{Adaptive Sampling.}
\label{fig:adaptive_sampling}
\end{figure}

The first step is to transform the polar grids onto Cartesian grids in order to uniformize formats for its posterior fusion onto the drivable grid. This process is done using a method called adaptive sampling \cite{adaptive_sampling}, which consists of selecting a set of random samples from the polar grid within the square cell of a Cartesian grid and then averaging the result. The number of random samples is determined using:

\begin{equation}
    ns(x,y) = \frac{\Delta x^2}{((r+\frac{\Delta r}{2})^2-(r-\frac{\Delta r}{2})^2)\Delta \theta} = \frac{\Delta x^2}{r\Delta r \Delta \theta}
\end{equation}

\noindent where $ns(x,y)$ is the number of samples determined for the cell at coordinates $(x,y)$, $\Delta x$ is the resolution of the Cartesian grid and $r$ is the radial distance of the center of the cell. Figure~\ref{fig:adaptive_sampling} shows a diagram of the adaptive sampling process where the most relevant magnitudes to compute $ns(x,y)$ are displayed and an example set of random samples is portrayed as purple dots. 

\subsubsection{Classified Grid to probability}
The Classified Grid is modeled as a probability of drivability grid, called the Classified Probability Grid ($CGP$). This is achieved by matching point types with corresponding probabilities following the algorithm sketched in Algorithm~\ref{alg:ground_probability}. This algorithm shows that a fixed probability is assigned to each cell depending on the label and intensity of the corresponding point.  The inclusion of intensity evaluation aims  to leverage the typically poor reflectivity of road areas, associated with  small intensity values, to improve the ground/sidewalk segmentation coming from the Channel-based algorithm.

\begin{algorithm}[htbp]
\begin{algorithmic}[1]
\Procedure{Ground probability}{}
\For{all cells in Classified Grid}
\If{$cell.label = curb$} 
    \State $CGP_{u,v} = \lambda_{max}$
\EndIf
\If{$cell.label = sidewalk$} 
\If{$cell.intensity > \gamma$} 
    \State $CGP_{u,v} = \lambda_{max}$
\EndIf
\EndIf
\If{$cell.label = ground$} 
\If{$cell.intensity <= \gamma$} 
    \State $CGP_{u,v} = \lambda_{min}$
\EndIf
\EndIf
\EndFor
\EndProcedure
\end{algorithmic}
\caption{Classified Grid to probability}\label{alg:ground_probability}
\end{algorithm}

\noindent There, $\lambda_{max}$ and $\lambda_{min}$ are the maximum and minimum probabilities assigned to the different types of points, $\gamma$ is the intensity threshold established to identify road surfaces and $(u,v)$ are the pixel coordinates of the grid.

\subsubsection{Angular grid to probability}

\begin{figure}[htbp]
\centerline{\includegraphics[width=0.9\linewidth]{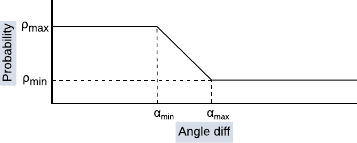}}
\caption{Conversion of angle difference to probability.}
\label{fig:angle_prob}
\end{figure}

The Angular Grid is modeled as a probability of drivability grid using the saturation function depicted in Figure~\ref{fig:angle_prob}. As introduced in Section~\ref{sec:angular_grid}, the Angular Grid uses angular gradients to detect abrupt changes on the ground that help identify the difference between road, sidewalk and obstacles. Based on that, each angle difference gets a corresponding probability that decreases linearly within maximum and minimum limits.

The generated probability is stored in the grid following a saturation function that uses a equation of a straight line optimized using a min-max approach:
\begin{equation}
     AGP_{u,v}  = \min(\rho_{max},\max(\rho_{min}, k\alpha + b)) 
\end{equation}
\begin{align}
    k &= \frac{\rho_{min}-\rho_{max}}{\alpha_{max}-\alpha_{min}} & b &= \rho_{max} - k\alpha_{min}
\end{align}

\noindent where $(u,v)$ are pixel coordinates, $\rho_{min}$, $\rho_{max}$, $\alpha_{min}$ and $\alpha_{max}$ are probability and angle parameter thresholds.

\subsubsection{Grid Fusion}

Finally, the two generated probability grids are fused and employed to update the estimation over time, following the formulation described in \cite{occupancy_grid}:

\begin{multline}
p(m_{u,v}|z_{i:t}) = \\ \left[ 
1 + \frac{1-p(m_{u,v}|z_t)}{p(m_{u,v}|z_t)} \frac{1-p(m_{u,v}|z_{t-1})}{p(m_{u,v}|z_{t-1})} \frac{p(m_{u,v})}{1-p(m_{u,v})}
\right]^{-1}
\end{multline}

\noindent where $m_{u,v}$ is a cell in the grid, $z_t$ represents the sensor input at time $t$, $p(m_{u,v}|z_{t})$ is the probability of drivability a cell given the current input and $p(m_{u,v}|z_{t-1})$ is the probability of a cell at the previous time step. $p(m_{u,v})$ is the prior probability and is defined as equal to 0.5, which represents complete uncertainty about whether the area is drivable or not. The probability function that models the fusion between the two inputs proposed here is:

\begin{equation}
    p(m_i|z_t) = (1-\sigma)AGP_{u,v} + \sigma CGP_{u,v} 
\end{equation}

\noindent where $\sigma$ is a weight parameter that calibrates the influence of the Angular Grid versus the Classified Grid and is determined experimentally. This function could be modified to host additional inputs.

\section{Experiments}

This section describes the methodology used for validating the proposed approach. It includes the presentation of the selected dataset, the algorithm baselines that serve as reference, a thorough quantitative analysis, and a set of selected representative cases as qualitative analysis. 

\subsection{Dataset}
The dataset selected to validate the proposed approach is the Waymo Perception Open Dataset \cite{waymodataset}. This is a modern dataset that offers a broad variety of urban scenes: wide avenues, narrow residential roads, multiple types of intersections, medians, driveways and varying degrees of traffic and weather. The experiments were done using the complete LiDAR sensor set which consists in one top dense LiDAR sensor and four side sparse LiDAR sensors. The dataset also offers map data formed by polylines that define lane centers, lane boundaries, road boundaries, crosswalks, stop signs, and entrances to driveways. The map road boundaries were used as ground truth for the algorithm evaluation. 

\subsection{Baselines}
In order to contextualize the performance of the algorithm, two relevant works were chosen for comparison: BGK~\cite{bgk} and Rangenet++~\cite{rangenet++}. The motivation behind choosing these approaches was to have two modern LiDAR-only algorithms representing each of the two major taxonomical families: non-learning-based and learning-based. 

BGK's parameters were tuned experimentally to reach the maximum possible performance in this dataset. Rangenet++ was trained specifically for the Waymo Perception dataset. For training and testing we used  a random 80/20 split on the Waymo training subset and for validation we used a random 80/20 split on the remaining training data. The complete Waymo training subset consists of 798 sequences of 40 LiDAR frames fully labelled each (1 out of 5 of the 200 LiDAR frames per sequence). This amounts to 31920 fully labelled LiDAR frames used for the training process. 

Both algorithms were fitted in the proposed framework in order to enable comparisons. This is necessary as BGK and Rangenet++ produce different outputs that are not directly comparable. BGK generates an angle difference grid that gets traduced into drivable area estimation through angle thresholding. Here, it gets transformed into probability using the same process described in Section~\ref{sec:drivable_grid} and Figure~\ref{fig:angle_prob}. Rangenet++ produces a fully labeled pointcloud that includes labels for road, sidewalk and different types of obstacles. Here, using Algorithm~\ref{alg:ground_probability}, without using the intensity since Rangenet++ already uses it internally, the labelled pointcloud is rasterized onto a drivable grid for evaluation.

\subsection{Quantitative Analysis}
The three algorithms were evaluated using the Waymo Perception validation subset, which consists in 202 sequences of 20 seconds of duration with 200 LiDAR frames each. Out of this 202 sequences, 14 were  retired from evaluation due to these reasons: heavy-weather situations that were affecting LiDAR range, ego-vehicle standing still on a crosswalk with only pedestrians on sight or extremely high-traffic where the LiDAR sensors could only detect other vehicles. This results in 188 sequences and a total of 37600 LiDAR frames used for evaluation.

The metrics used for the analysis of the drivable area estimation performance were: Precision (\textbf{PRE}), Recall (\textbf{REC}), F-measure (\textbf{F1}) and Balanced Accuracy (\textbf{B-ACC}). Precision reflects the accuracy of the algorithms, Recall gives information about how complete is the estimation, F-measure combines the two previous metrics to give an overall performance indicator and Balanced Accuracy is a measure of correct classification when the classes are imbalanced. The metrics are computed as follows: 
\begin{align}
    PRE &= \frac{TP}{TP+FP} & REC &= \frac{TP}{TP+FN}
\end{align}
\begin{equation}
     F1 = 2\frac{PRE \cdot REC}{PRE+REC}
\end{equation}
\begin{equation}
    \textit{B-ACC} = \frac{1}{2}\left( \frac{TP}{TP+FN}+\frac{TN}{TN+FP} \right)
\end{equation}
\noindent where \textit{TP}, \textit{FP}, \textit{TN} and \textit{FN} stand for True Positive, False Positive, True Negative and False Negative, respectively. The criteria to be marked as positive are to have a probability of drivability bigger than 0.5, with the true values falling within the map road boundaries, and the false values falling outside the map road boundaries. The criteria to be marked as negative is to have a probability of drivability smaller or equal to 0.5 with the true values falling outside the map road boundaries and the false values within the map road boundaries.

For the execution of the experiments, the set of LOGIC parameters were chosen once and then remained fixed for every scenario. They can be seen in Table~\ref{tab:parameters}. The parameters that have two values correspond with minimum and maximum respectively.

\begin{table}[htbp]
\caption{LOGIC Parameters}
\begin{center}
\bgroup
\setlength\tabcolsep{5.5pt}
\begin{tabular}{|c|c|c|c|c|c|c|c|c|c|c|}
\hline
$\Delta \theta[deg]$ & $\Delta r[m]$ & $\Delta x[m]$ & $\rho$ & $\alpha[deg]$ & $\lambda$ & $\sigma$ & $\gamma$ \\
\hline
1.0 & 0.5 & 0.1 & 0.4/0.6 & 0.0/5.0 & 0.4/0.9 & 0.7 & 0.1 \\
\hline
\end{tabular}
\egroup
\end{center}\label{tab:parameters}
\end{table}

The presented metrics were calculated for every frame of the 188 sequences and then averaged. The Drivable Grid dimensions correspond with a square with 50 meter sides. The results can be seen in Table~\ref{tab:quantitative_analysis}.

\begin{table}[htbp]
\caption{Drivable area estimation performance analysis}
\begin{center}
\begin{tabular}{|c|c|c|c|c|}
\hline
\textbf{} & \textbf{PRE}& \textbf{REC}& \textbf{F1}&\textbf{B-ACC}\\
\hline
\textbf{LOGIC}& \textbf{0.891} & 0.689 & \textbf{0.762} & \textbf{0.809}\\
\hline
\textbf{BGK}& 0.607 & \textbf{0.859} & 0.695 & 0.693  \\
\hline
\textbf{RANGENET++}& 0.774 & 0.730 & 0.734 & 0.773 \\
\hline
\end{tabular}
\end{center}\label{tab:quantitative_analysis}
\end{table}

It can be noticed that LOGIC has an average higher F-measure than the other two algorithms, which means that it is able to more consistently detect drivable area in the changing environments offered by the Waymo dataset. Its strength comes from being more accurate, as the Precision value indicates, even though BGK is able to provide a more complete collection of the drivable area, as denoted by the Recall values. This might be happening because BGK uses only angular differences between estimated heights, which might be overtly smoothing surfaces and generating an optimistic drivable area estimation. One reason that could explain the LOGIC Recall value is that the Drivable Grid takes time to converge to smaller probabilities of drivability. The Balanced Accuracy column shows that LOGIC is also correctly detecting the drivable area, even when accounting for imbalances in the dataset classes while outperforming the other two approaches.

In order to illustrate the effect that the Drivable Grid dimensions had on the algorithms' performance, another study was carried out measuring F-measure for every sequence while varying the grid size. The results can be seen in Table~\ref{tab:quantitative_analysis_distance}, where each column refers to a size of the Drivable Grid's side in meters.
\begin{table}[htbp]
\caption{Drivable area estimation F-measure analysis divided by grid size}
\begin{center}
\begin{tabular}{|c|c|c|c|c|}
\hline
\textbf{} & \textbf{25m}& \textbf{50m}& \textbf{75m} & \textbf{100m}\\
\hline
\textbf{LOGIC}& \textbf{0.832} & \textbf{0.762} & \textbf{0.681} & \textbf{0.605}\\
\hline
\textbf{BGK}& 0.791 & 0.695 & 0.628 & 0.574 \\
\hline
\textbf{RANGENET++}& 0.807 & 0.733 & 0.660 & 0.601 \\
\hline
\end{tabular}
\end{center}\label{tab:quantitative_analysis_distance}
\end{table}

Here, Rangenet++ and LOGIC remain closely matched throughout the experiments, with our proposal demonstrating superiority. It is interesting to see that even at the maximum distance, LOGIC still matches the other approaches due to the interpolating height estimation method proposed. Overall, the quantitative experiments show that the proposed method is able to match state-of-the-art algorithms of different taxonomical families using only geometrical and intensity features with no case-by-case parameter tuning.

\subsection{Qualitative Analysis}

\begin{figure*}[htbp]
\centerline{\includegraphics[width=\textwidth]{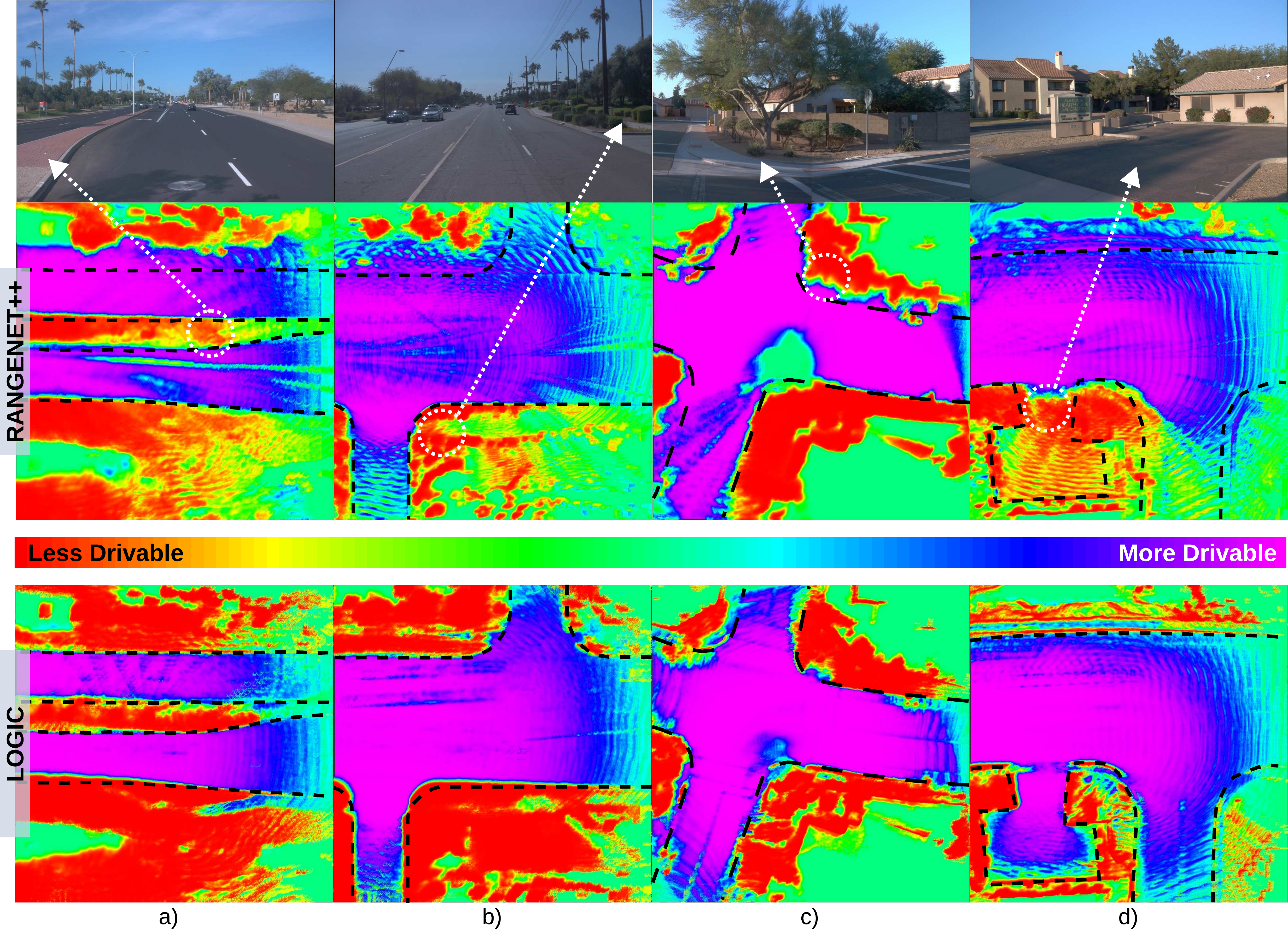}}
\caption{Qualitative experiments. The first row shows an image frame from the front-facing camera of the Waymo dataset, the second row shows the Drivable Grid of the scene produced using Rangenet++ and the third row the Drivable Grid produced by LOGIC. White dotted lines indicate the correspondence between camera image and Drivable Grid for reference. Black dotted lines represent the road ground truth. The color coding of the Drivable Grid represents drivability with colder meaning more drivable and warmer meaning less drivable.}
\label{fig:qualitative}
\end{figure*}

This section presents a qualitative analysis performed on selected scenes from the Waymo validation subset. The scenes try to reflect common urban scenes with different types of road layouts. Rangenet++ was selected for comparison against the proposed approach, as it outperformed the other selected baseline.

Figure~\ref{fig:qualitative} shows the results of the qualitative analysis where the Drivable Grids produced by each algorithm are compared in four selected cases. 

The first case, appearing in Figure~\ref{fig:qualitative}a, shows the performance of drivable area estimation on a road with a traffic median in the middle. Both algorithms are able to detect the road behind the median, but Rangenet++ oversegments it and partially classifies sidewalk area as drivable. In the LOGIC Drivable Grid, it is possible to see how the algorithm, leveraging intensity values, corrects the propagated sidewalk classification that appears on the trails behind the median without incurring in over-segmentation. 

Figure~\ref{fig:qualitative}b shows a wide road with far-away curbs. Here Rangenet++ also incurs in oversegmentation of the road and occasional low obstacle confidence in the sidewalk, as denoted by the green areas outside of the ground truth. On the other hand, LOGIC is able to correctly detect the drivable area with high confidence on both sides of the road. 

Figure~\ref{fig:qualitative}c shows an intersection with sidewalks that decrease in height until they meet the road. This type of sidewalk presents a challenge for drivable area estimation algorithms because there is a very slight height gradient between the two surfaces. Both algorithms incur in oversegmentation in that area even though LOGIC performs slightly better. The difference in color and therefore LiDAR intensity values between the road and the sidewalk might be making the difference. 

Finally, Figure~\ref{fig:qualitative}d displays a residential road with a driveway. In this scenario, LOGIC successfully detects that the entrance to the driveway that crosses a sidewalk is indeed drivable. Conversely, Rangenet++ faces challenges in accurately discerning drivability in this area. Both algorithms incur in oversegmentation or exhibit low confidence in non-drivable estimation on the green area outside of the map in the bottom right corner. 

Overall, the qualitative experiments show that LOGIC is able to correctly detect the drivable area in more cases than Rangenet++ while avoiding oversegmentation. This observation aligns with the Precision and Recall values presented in the previous section.

\section{Conclusions}

In this work, LOGIC, a drivable area estimation method that only uses LiDAR as an input is presented. The algorithm exploits geometrical features, intensity evaluation and relations between neighbouring points to generate homogeneous drivable probabilistic grids. This was achieved by computing two observed grids: one from pointcloud classification and another one from angle differences in a height map. Then, those grids were modelled in terms of probability and estimated over time to generate a Drivable Grid. Additionally, the fusion framework allows for the accommodation of any number of inputs while producing a stable drivable area estimation. The experimental evaluation suggests that LOGIC is able to perform in a varied and exhaustive dataset, matching state-of-the-art algorithms from different taxonomical families without depending on case-by-case parameter tuning. 

\bibliographystyle{IEEEtran}
\bibliography{IEEEabrv,bibliography}

\end{document}